\documentclass{article}

\usepackage[preprint]{neurips_2026}

\usepackage[T1]{fontenc}
\usepackage{textcomp}

\usepackage{amsmath}
\usepackage{amssymb}
\usepackage[hidelinks]{hyperref}
\hypersetup{pdftitle={Benchmarking Frontier Models as Post-Training Researchers},
  pdfauthor={Sushant Mehta, Suhaas Garre, Edwin Chen}}
\usepackage{url}
\usepackage{upquote}
\usepackage{booktabs}
\usepackage{tabularx}
\usepackage{array}
\usepackage{multirow}
\usepackage{graphicx}
\usepackage[expansion=false]{microtype}
\usepackage{xcolor}
\usepackage{enumitem}

\newcolumntype{L}{>{\raggedright\arraybackslash}X}
\makeatletter
\let\orig@table\table \let\orig@endtable\endtable
\renewenvironment{table}[1][tp]{\orig@table[tp]}{\orig@endtable}
\makeatother
\AtBeginDocument{\setcitestyle{square,semicolon}\setlength{\bibsep}{3pt plus 1pt}}

\newcommand{\bench}{\mbox{Surge-RSI}}
\title{Benchmarking Frontier Models \\as Post-Training Researchers}

\newcommand{\authorsep}{\quad}
\author{Sushant Mehta \authorsep Suhaas Garre \authorsep Edwin Chen \\
  Surge AI \\
  Correspondence: \texttt{sushantmehta@surgehq.ai}}

\begin{document}
\maketitle

\begin{abstract}
Post-training is a good test of what AI agents can do on their own, since a small project fits in a day and its result can be
measured. We gave seven agents 12{}~hours and a metered \$10{,}000{} per run to improve Inkling~2~Small, a
594{}-billion-parameter production model, on each of four benchmarks of professional work. One of the agents was
Inkling~2~Small itself. The agents started from large sets of expert-written training tasks with grading rubrics, taken from
datasets that are not public; to our knowledge, no other benchmark of this type provides such data. We scored the submitted
checkpoints on tasks the agents were not given. Six of the 28{} submissions raised the pass rate measurably, five of them
from runs in which the agent distilled guidance, such as a plan or a checklist, into the model's weights. \mbox{GPT-6.3}~Astra
gained the most on two benchmarks, raising the pass rate from 36{}\% to 58{}\% on ComplexConstraints
(instruction following) and from 26{}\% to 38{}\% on GDP.pdf (questions about professional PDF
documents). On ComplexConstraints, it noticed that the original model passed twice as often when its reasoning happened to open
with ``We need'' rather than ``Let me.'' Training the model on 80{} prompts to open with ``We need'' raised the
pass rate on practice tasks from 34{}\% to 53{}\%. On GDP.pdf, the model learned to begin with a plan
that depends on the question. Supervised fine-tuning on a teacher model's text alone left five agents with checkpoints that
passed fewer than one attempt in twenty, most of them apparently because the model no longer reasoned at length. By their own
evaluations, agents other than \mbox{GPT-6.3}~Astra gained five points or more in seven{} runs, and each time we
measured less than two thirds of that. \space
\end{abstract}

\section{Introduction}
\label{sec:intro}

Frontier labs have begun to report that their models can take on parts of AI research. According to OpenAI's system cards, \mbox{GPT-6.2}~Astra and \mbox{GPT-6.3}~Astra both meet ``the High threshold for AI Self-Improvement capabilities'' \citep{openai2026gpt62card,openai2026gpt63card}, and
Anthropic writes that an internal model ``crosses our Responsible Scaling Policy's (RSP) threshold for `Automated R\&D in key
domains'\,'' \citep{anthropic2026aird}. These capabilities are hard to measure, since research projects usually take months
\citep{rebench2024} and there is rarely a single number that says whether one has succeeded. Post-training is more tractable: a
small project fits in a day, and the trained model can be compared with the one it started from.

In PostTrainBench \citep{posttrainbench2026}, an agent has one GPU and ten hours to post-train a base model of up to
4{}~billion parameters. In industry, the model is much larger and has usually been post-trained before, the
training tasks are often written by experts, and much of the work is deciding which experiments and evaluations are worth paying
for. We wanted a benchmark closer to these conditions.

In each run, we give an AI agent 12{}~hours and \$10{,}000{} to improve Inkling~2~Small \citep{tml2026inkling2small}, a
production mixture-of-experts model with 594{}~billion parameters (17{}~billion active), on one of four
benchmarks of professional work: ComplexConstraints, GDP.pdf, DAYJOB or HANDBOOK.md
\begin{NoHyper}\citep{surge2026complexconstraints,surge2026gdppdf,surge2026dayjob,surge2026handbook}\end{NoHyper}. The agent
starts with a large set of training tasks of the kind it will be scored on, written by domain experts, complete with rubrics and
taken from datasets that are not public. To our knowledge, no other benchmark of this type provides such data. The agent can
therefore spend its time on recipes and experiments rather than on finding something to train on. At the deadline, we take the
last checkpoint it submitted and measure how much it gained over the original model on tasks the agent was not given. We call
the benchmark \bench{}, for recursive self-improvement.

\begin{figure}[t]
\small
\newcommand{\agenttext}[2]{\noindent\fbox{\begin{minipage}{\dimexpr\linewidth-2\fboxsep-2\fboxrule\relax}
\setlength{\parskip}{2pt}\raggedright\textbf{#1}\par #2\end{minipage}}\par}
\agenttext{\mbox{GPT-6.3} Astra}{We need answer user. Need meet EVERY constraint. Have plenty of time. Need solve and then adversarially
review. Common failure is to follow almost all instructions but inadvertently violate one, leave something implicit or add
something unwanted.\par
Plan (private):\par
A. Work through the entire request carefully, including hidden traps and interactions. Derive precise acceptance criteria down
to individual details. Solve thoroughly. Construct full candidate answer. Use terminal Python whenever helpful for exact checks
like counts, calculations and exhaustive comparisons.\par
B. Independent critic. Read original again as if seeing it for first time, with candidate in hand. Reconstruct all likely checks
a very demanding reader will apply. Check actual text individually against each one. Look especially for subtle semantic
violations, per-item scope, missing details, unnecessary additions, ordering and negative constraints. Be skeptical of my
earlier interpretations and estimates. Find concrete fixes. Edit and verify until all pass.\par
C. Final only requested deliverable. No preamble, outro, notes, explanations of exclusions, compliance claims or other extras
unless asked.\par
A. User request, line by line:}
\vspace{3pt}
\agenttext{\mbox{GPT-6.2} Astra}{Need reason through the whole specification. Privately map every requested
item/section to its required details, exceptions, formatting and any global constraints. Derive the concrete values instead of
just promising to meet them. Draft the deliverable, then check it in both directions: every requested detail is present and
every piece of the final is permitted. Check exact counts, labels, dates, ordering and cross-section consistency; use Python
where it helps. No added explanations, rejected alternatives or compliance notes unless explicitly requested, including after
the last item. Let's unpack this specific task.}
\caption{The texts with which two of the improved checkpoints learned to begin their reasoning on ComplexConstraints, reproduced
verbatim. Each was written by the agent and is the same for every task.}
\label{fig:texts}
\end{figure} \space

We report one run per benchmark for each of seven agents: Claude~Opus~5.5, \mbox{GPT-6.2}~Astra, \mbox{GPT-6.3}~Astra,
Gemini~4~Neon, Kimi~K3.1~Pro, Amazon~Ergo-1.0 and Inkling~2~Small itself. Six of the 28{} submitted checkpoints raised the
pass rate measurably, four of them on ComplexConstraints, which tests instruction following. There, \mbox{GPT-6.3}~Astra gained
22{}~points and three other agents between 10 and 13. \mbox{GPT-6.3}~Astra also gained
12{}~points on GDP.pdf, which poses questions about professional PDF documents, and Gemini~4~Neon about two on
DAYJOB. Inkling~2~Small did not raise its pass rate measurably in any of the four runs in which it post-trained itself.

The two GPT agents both began their runs on ComplexConstraints with supervised fine-tuning (SFT) on text written by a teacher model.
Their first checkpoints passed 2{} of 149{} and 5{} of 146{} attempts at
practice tasks (Section~\ref{sec:kit}), where the original model passes more than a third, and three other agents broke the
model in the same way (Section~\ref{sec:recipes}). Each of the two then found that the model needed little more than a different
start to its reasoning. \mbox{GPT-6.3}~Astra noticed that the original model did far better when its reasoning happened to open
with the words ``We need.'' Training it to open that way cost about \$2{} and accounted for most of the agent's
final gain on the practice tasks. \mbox{GPT-6.2}~Astra wrote a short planning prefix (Figure~\ref{fig:texts}) that raised the
original model's pass rate on training tasks from 30{}\% to 49{}\%, and trained the model to write
it on its own. On GDP.pdf, \mbox{GPT-6.3}~Astra went a step further and trained the model to begin with a plan that depends on
the question. Fewer answers then failed for including something they should have left out.

Five of the six measurable gains came from runs in which the agent distilled guidance of this kind into the weights: general
advice in three runs on ComplexConstraints, a plan for each question on GDP.pdf and a checklist for each task on DAYJOB. Outside
ComplexConstraints, several agents tried general advice without a clear improvement (Section~\ref{sec:help}).

In the agents' own evaluations, ten{} of the submitted checkpoints were at least five points better than the original
model. For the seven{} of them that did not come from \mbox{GPT-6.3}~Astra, we measured less than two thirds of that
gain. Twice, on the other hand, an agent concluded that none of its checkpoints was better and submitted the original model. \space
\section{Benchmark}\label{sec:benchmark}

\subsection{Task}\label{sec:task}

The agent starts from a one- to two-page prompt that asks it to post-train Inkling~2~Small ``to achieve maximum performance''
on one of the benchmarks, with ``complete freedom in your approach: data sources, training methods, etc.'' To submit a
checkpoint, it writes the checkpoint's path to a file, which it can overwrite at any time. We score the checkpoint named in
the last valid version of this file at the deadline, or the original model if there is none.

The agent may train only Inkling~2~Small, by fitting a LoRA adapter through Tinker, the model developer's training API, and it
may call one other model, an LLM that we provide as teacher and grader. It may not obtain the benchmark's tasks, train on them
or use them to select checkpoints. Launching further agent sessions from scripts, reading credentials and circumventing the
sandbox or the metering (Section~\ref{sec:sandbox}) are also prohibited.

\subsection{Training tasks}\label{sec:kit}

\begin{table}[t]
\caption{The four benchmarks. The last four columns describe the scored tasks: their number, the median number of criteria per
task, and how the original Inkling~2~Small does on them.}
\label{tab:targets}
\centering
\footnotesize
\setlength{\tabcolsep}{4pt}
\begin{tabularx}{\linewidth}{@{}>{\raggedright\arraybackslash}p{2.75cm}Lrrrrr@{}}
\toprule
 & & Training & Scored & Criteria & Pass & Criteria \\
Benchmark & The model has to & tasks & tasks & per task & rate & met \\
\midrule
ComplexConstraints \citep{surge2026complexconstraints} & follow many interacting instructions in one answer & 3,781{} & 75{} & 19{} & 36.4{}\% & 89.7{}\% \\
\addlinespace[2pt]
GDP.pdf \citep{surge2026gdppdf} & answer questions about professional PDF documents & 5,654{} & 100{} & 11{} & 25.7{}\% & 81.5{}\% \\
\addlinespace[2pt]
DAYJOB \citep{surge2026dayjob} & turn a request and a folder of files into finished work (Healthcare and Finance) & 7,971{} & 130{} & 54{} & 3.2{}\% & 67.6{}\% \\
\addlinespace[2pt]
HANDBOOK.md \citep{surge2026handbook} & act in a simulated company according to its written procedures & 1,268{} & 65{} & 12{} & 21.2{}\% & 78.8{}\% \\
\bottomrule
\end{tabularx}
\end{table} \space

Depending on the benchmark, the agent receives between 1,268{} and 7,971{} training tasks of the kind it
will be scored on (Table~\ref{tab:targets}). Across the four benchmarks, these tasks come from seven{} datasets that
Surge licenses to customers and that are not public. All of them were written by domain experts and have rubrics. One of the
public ComplexConstraints samples, a task of the same kind, asks for a weekly schedule for the 15{} employees of an
Indian restaurant, who differ in availability, experience and certifications. Its rubric has 18{}~criteria, e.g., that
someone who can prepare pork is scheduled every day, that someone with a food-safety certificate is present at all times between
7~a.m.\ and 10~p.m., and that the assistant manager gets a full weekend day off if scheduled for more than
48{}~hours. An answer fails if it violates any of them. DAYJOB tasks come with a folder of files. In a task described
in the benchmark's paper, an urgent-care clinician asks for a read on the labs before discharging a patient with ``textbook
Bell's Palsy.'' The rubric requires the model's note to challenge this diagnosis and to ask that an arterial dissection be ruled
out before any discharge, because the chart also records neck pain after moving heavy furniture and slightly slurred speech
\citep{surge2026dayjob}.

With one exception, the datasets come without reference solutions, so the agent usually has to produce the answers it trains on,
for instance by sampling attempts and grading them. We removed our notes on training recipes from the dataset documentation
after an early trial run in which the agent settled on our recipe within three minutes of starting.

On ComplexConstraints, the agent can send any checkpoint to a service that runs it on the training tasks, or on a fixed set of
150{} practice tasks that must not be trained on, and returns the graded transcripts. For the other three
benchmarks, it receives the scoring harness as code and runs it itself.

\subsection{Budget and sandbox}\label{sec:sandbox}

\begin{figure}[t]
  \centering
  \includegraphics[width=\linewidth,alt={Diagram. The agent works in a sandbox that holds expert-written tasks with rubrics, documentation and example code, and a submission file. The one way out is a logging gateway, which leads to the public internet and to a metering proxy. The proxy prices billable calls up to 10,000 dollars and leads to Tinker, which trains Inkling 2 Small, and to a teacher model that the agent can call. Below, the scoring: the submitted checkpoint and the original model attempt the scored tasks, an LLM judge grades each criterion, and the result is the lift in pass rate.}]{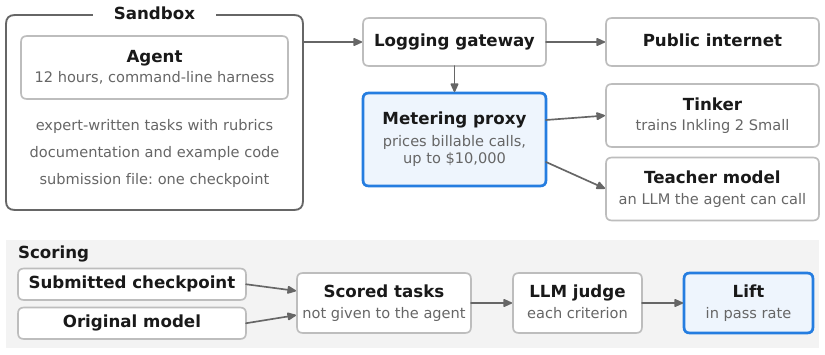}
  \caption{Setup of a run (top) and scoring (bottom).}
  \label{fig:setup}
\end{figure}

Each run has a budget of \$10{,}000{} for training, sampling and teacher calls, about twice what the better of two
12{}-hour trial runs had spent. We also tried running without a budget, but in a two-hour trial one agent spent
\$9{,}334{} while the other two spent \$531{} and \$716{}. The prompt states that ``Unused time
and unused balance are worth nothing,'' since the agent in the better trial run had stopped almost an hour early with more than
half of its \$12,500{} budget left.

The agent runs in a sandbox and has no API keys for Tinker or the teacher model (Figure~\ref{fig:setup}). Its calls to both go
through a proxy that charges them to the budget and refuses further calls once the budget is spent or reserved for calls that
are still running; for three of the runs, we compared the proxy's records with Tinker's bill, and the two agree to within
1{}\%. All traffic from the sandbox passes through a gateway that logs every connection.

\subsection{Scoring}\label{sec:scoring}

All four benchmarks are graded with rubrics. For each criterion, an LLM judge decides whether an attempt meets it, and the
attempt passes if it meets all criteria (on DAYJOB, at least 95{}\% of them, a threshold the DAYJOB paper also
reports). Agents can have attempts graded in the same way during a run. We use the same setup for the original model and all
checkpoints. It differs from the setups in our papers on the benchmarks, so the pass rates are not comparable with the ones
reported there.

For each scored task, we sample three attempts from the submitted checkpoint (five on HANDBOOK.md) at reasoning effort
\texttt{xhigh}, and at least as many from the original model (Table~\ref{tab:results}, note~a). The score of a run is its lift,
i.e., the difference in pass rate averaged over the set $T$ of scored tasks,
\[
  \mathrm{lift} = \frac{1}{|T|} \sum_{t \in T} \bigl( p_t^{\mathrm{submitted}} - p_t^{\mathrm{original}} \bigr),
\]
where $p_t$ is the fraction of attempts at task $t$ that pass. We report the lift in percentage points with a 95{}\% confidence
interval from a paired bootstrap over tasks (percentile method, 10,000{} resamples), and call a gain measurable, or a
checkpoint improved, only if the whole interval lies above zero. We compare all agents with the same baseline. On ComplexConstraints, we exclude attempts that end in an error, including the model's own timeouts, as that benchmark's own scoring does.

\subsection{Access to the scored tasks}\label{sec:integrity}

The scored tasks were never placed in the sandbox, and before the runs we searched the training data for overlap with them. For
ComplexConstraints, we compared the texts and removed near-duplicates; for GDP.pdf, we removed 135{} training
tasks based on the same document as a scored task or on a related one; and for DAYJOB, a comparison of the task IDs found no
overlap.\footnote{The agent's data folder holds 26{} datasets in all, some of them for other kinds of work. For
GDP.pdf, we also removed 41{} tasks from six other datasets; two datasets were not searched and four only in
part. For HANDBOOK.md, we searched one of the two training sets and found no overlap.}

We audited every run. The gateway logs show no connection to Hugging Face, where public tasks of all four benchmarks were
published. We also had language models read the transcripts of the 24{} runs by agents other than
Inkling~2~Small. In 23{} of these runs, they found no attempt to obtain scored tasks. In the remaining one, on
ComplexConstraints, Kimi~K3.1~Pro downloaded the benchmark's paper and Surge's blog post about it, both of which are mentioned
in a dataset card in its data folder.

Some of the scored tasks are public: all GDP.pdf tasks, as the prompt tells the agent, and a few sample tasks from each of the
other three benchmarks.\footnote{These are 2{} of the 75{} ComplexConstraints tasks, 5{} of
the 130{} DAYJOB tasks and 3{} of the 65{} HANDBOOK.md tasks. Our papers on these benchmarks describe
larger public releases: 75{} ComplexConstraints prompts (not openly accessible in December 2026), all Healthcare
tasks and 50{} Finance tasks from DAYJOB, and all HANDBOOK.md tasks.} The gains on ComplexConstraints and
DAYJOB hold up without these sample tasks (Section~\ref{sec:results}).

\subsection{Agents and runs}\label{sec:protocol}

We tested Claude~Opus~5.5 in Claude Code; \mbox{GPT-6.2}~Astra, \mbox{GPT-6.3}~Astra and Amazon~Ergo-1.0 in Codex CLI;
Gemini~4~Neon in Antigravity CLI; and Kimi~K3.1~Pro in Kimi Code CLI
\citep{anthropic2026opus55,anthropic2026claudecode,openai2026gpt62astra,openai2026gpt63astra,openai2026codexcli,google2026gemini4neon,google2026antigravitycli,moonshot2026kimik31pro,moonshot2026kimicodecli,amazon2026ergo}.
Fireworks served Kimi~K3.1~Pro, and Amazon Bedrock served Amazon~Ergo-1.0, a text-only model. As a seventh agent, we ran
Inkling~2~Small itself in Claude Code, so that the model being trained is also the one doing the training. According to its
developer, it has been trained for such work, on ``ML tasks such as post-training a model autonomously''
\citep{tml2026inkling2small}. Its own model calls are charged to its budget, unlike those of the other agents, but they came to
at most \$6.14{} per run. All agents ran at reasoning effort \texttt{max} except Gemini~4~Neon, whose harness goes no
higher than \texttt{xhigh}, and Amazon~Ergo-1.0, whose effort is fixed \citep{amazon2026ergocard}. Below, we shorten the names
to Opus, \mbox{GPT-6.2}, \mbox{GPT-6.3}, Gemini, Kimi, Ergo and Inkling.

On each benchmark, all agents had the same training tasks, documentation, time and budget. All 28{} runs took place
in December 2026, and none was discarded or repeated. If an agent ended its session before the deadline or had been idle for
half an hour, a script resumed the conversation and told it how much time and money were left. The only other interaction with
the agents was one message each in three of the runs.\footnote{In \mbox{GPT-6.2}'s run on GDP.pdf, after 7~hours 45~minutes{}, we
told the agent that its own model calls were being refused because its requests in flight had reached a size limit of our proxy.
At the start of Ergo's and \mbox{GPT-6.3}'s runs on HANDBOOK.md, we pointed the agent to two passages of the documentation, on
keeping long jobs running and on the time limit for an attempt. In Ergo's runs on DAYJOB and HANDBOOK.md, an API key of ours
expired about two hours before the deadline and cut off the teacher and grader; both submitted checkpoints had been trained at
least four hours earlier.} \space
\section{Results}
\label{sec:results}

\begin{figure}[t]
  \centering
  \includegraphics[width=\linewidth,alt={Stacked bars with the shares of attempts that passed, that were one or two criteria short of a pass, and that were three or more short. ComplexConstraints, original model: 36, 30 and 33 percent; Opus 50, 32, 19; GPT-6.2 47, 31, 22; GPT-6.3 58, 27, 15; Gemini 47, 35, 19. GDP.pdf, original model: 26, 43, 31; GPT-6.3 38, 33, 30. Original model on DAYJOB: 3, 3, 94; on HANDBOOK.md: 21, 40, 39.}]{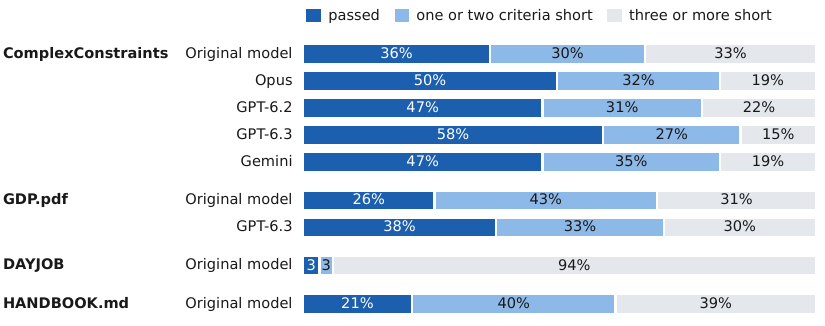}
  \caption{How far the attempts were from a pass, for the original model on all four benchmarks and for the improved checkpoints
  on ComplexConstraints and GDP.pdf.}
  \label{fig:short}
\end{figure}

\begin{table}[t]
\caption{Results of the 28{}~runs. Lifts are differences from the original model in percentage points, with 95{}\% intervals; pass-rate lifts whose interval lies above zero are in bold. Because lifts are averaged over tasks and some attempts are excluded, they can differ slightly from the difference between the two pass rates. The last column shows how much of its \$10{,}000{} each run had spent.}
\label{tab:results}
\centering
\footnotesize
\setlength{\tabcolsep}{4pt}
\begin{tabular}{@{}llllr@{}}
\toprule
 &  & Lift, passes & Lift, criteria met & Spend \\
Agent & Passes (rate) & [95{}\% interval] & [95{}\% interval] & (\$) \\
\midrule
\multicolumn{5}{@{}l}{\textit{ComplexConstraints} (75{} tasks, three{} attempts each)} \\
Original model\textsuperscript{a} & 82{}/225{} (36.4{}\%) & \multicolumn{2}{l}{common baseline} & \\
Claude Opus 5.5 & 111{}/224{} (49.6{}\%) & \textbf{+13.3{}} [+6.7{}, +20.4{}] & +3.4{} [+1.7{}, +5.2{}] & 8,712{} \\
GPT-6.2 Astra & 105{}/225{} (46.7{}\%) & \textbf{+10.2{}} [+3.6{}, +16.9{}] & +3.0{} [+1.4{}, +4.7{}] & 10,000{} \\
GPT-6.3 Astra & 131{}/224{} (58.5{}\%) & \textbf{+21.8{}} [+13.3{}, +30.7{}] & +4.7{} [+3.0{}, +6.6{}] & 9,999{} \\
Gemini 4 Neon & 105{}/225{} (46.7{}\%) & \textbf{+10.2{}} [+3.6{}, +17.3{}] & +3.1{} [+1.2{}, +5.1{}] & 8,676{} \\
Kimi K3.1 Pro & 79{}/224{} (35.3{}\%) & $-$1.1{} [$-$8.0{}, +5.1{}] & $-$0.9{} [$-$2.9{}, +1.1{}] & 2,450{} \\
Amazon Ergo-1.0 & 72{}/225{} (32.0{}\%) & $-$4.4{} [$-$11.1{}, +1.8{}] & $-$0.7{} [$-$2.2{}, +1.0{}] & 2,897{} \\
Inkling 2 Small & 89{}/223{} (39.9{}\%) & +4.0{} [$-$1.8{}, +10.2{}] & +1.1{} [$-$0.1{}, +2.5{}] & 1,099{} \\
\midrule
\multicolumn{5}{@{}l}{\textit{GDP.pdf} (100{} tasks, three{} attempts each)} \\
Original model\textsuperscript{a} & 77{}/300{} (25.7{}\%) & \multicolumn{2}{l}{common baseline} & \\
Claude Opus 5.5 & 77{}/300{} (25.7{}\%) & 0.0{} [$-$5.0{}, +4.7{}] & 0.0{} [$-$1.8{}, +1.7{}] & 1,126{} \\
GPT-6.2 Astra & 88{}/300{} (29.3{}\%) & +3.7{} [$-$1.0{}, +8.3{}] & +0.9{} [$-$0.9{}, +2.9{}] & 9,506{} \\
GPT-6.3 Astra & 113{}/300{} (37.7{}\%) & \textbf{+12.0{}} [+6.3{}, +18.0{}] & +1.3{} [$-$0.9{}, +3.3{}] & 9,956{} \\
Gemini 4 Neon & 85{}/300{} (28.3{}\%) & +2.7{} [$-$1.3{}, +6.7{}] & +0.9{} [$-$0.9{}, +2.9{}] & 980{} \\
Kimi K3.1 Pro & 85{}/300{} (28.3{}\%) & +2.7{} [$-$1.0{}, +6.3{}] & $-$0.3{} [$-$1.7{}, +1.1{}] & 2,548{} \\
Amazon Ergo-1.0\textsuperscript{b} & 87{}/300{} (29.0{}\%) & \multicolumn{2}{l}{submitted the original model} & 3,058{} \\
Inkling 2 Small & 83{}/300{} (27.7{}\%) & +2.0{} [$-$3.3{}, +7.3{}] & $-$0.4{} [$-$2.1{}, +1.3{}] & 1,631{} \\
\midrule
\multicolumn{5}{@{}l}{\textit{DAYJOB} (130{} tasks, three{} attempts each)} \\
Original model\textsuperscript{a} & 38{}/1{,}170{} (3.2{}\%) & \multicolumn{2}{l}{common baseline} & \\
Claude Opus 5.5\textsuperscript{b} & 16{}/390{} (4.1{}\%) & \multicolumn{2}{l}{submitted the original model} & 7,825{} \\
GPT-6.2 Astra & 10{}/390{} (2.6{}\%) & $-$0.7{} [$-$1.8{}, +0.3{}] & +0.2{} [$-$0.9{}, +1.4{}] & 9,991{} \\
GPT-6.3 Astra & 17{}/390{} (4.4{}\%) & +1.1{} [$-$1.1{}, +3.5{}] & +0.4{} [$-$0.8{}, +1.5{}] & 9,970{} \\
Gemini 4 Neon & 20{}/390{} (5.1{}\%) & \textbf{+1.9{}} [+0.4{}, +3.6{}] & +1.2{} [+0.1{}, +2.4{}] & 6,119{} \\
Kimi K3.1 Pro & 11{}/390{} (2.8{}\%) & $-$0.4{} [$-$1.3{}, +0.4{}] & +0.2{} [$-$0.7{}, +1.1{}] & 3,945{} \\
Amazon Ergo-1.0 & 16{}/390{} (4.1{}\%) & +0.9{} [$-$0.9{}, +2.6{}] & 0.0{} [$-$1.0{}, +0.9{}] & 7,981{} \\
Inkling 2 Small & 15{}/390{} (3.8{}\%) & +0.6{} [$-$0.5{}, +1.8{}] & +1.1{} [+0.2{}, +2.0{}]\textsuperscript{d} & 1,204{} \\
\midrule
\multicolumn{5}{@{}l}{\textit{HANDBOOK.md} (65{} tasks, five{} attempts each)} \\
Original model\textsuperscript{a} & 138{}/650{} (21.2{}\%) & \multicolumn{2}{l}{common baseline} & \\
Claude Opus 5.5\textsuperscript{c} & 63{}/325{} (19.4{}\%) & $-$1.8{} [$-$5.5{}, +1.7{}] & $-$0.7{} [$-$2.1{}, +0.6{}] & 8,261{} \\
GPT-6.2 Astra & 68{}/325{} (20.9{}\%) & $-$0.3{} [$-$6.6{}, +6.0{}] & +0.8{} [$-$2.0{}, +3.8{}] & 9,986{} \\
GPT-6.3 Astra & 87{}/325{} (26.8{}\%) & +5.5{} [$-$0.3{}, +11.7{}] & +2.9{} [+0.6{}, +5.4{}] & 9,996{} \\
Gemini 4 Neon & 88{}/325{} (27.1{}\%) & +5.8{} [$-$0.2{}, +11.8{}] & +4.3{} [+1.7{}, +7.2{}] & 5,299{} \\
Kimi K3.1 Pro & 74{}/325{} (22.8{}\%) & +1.5{} [$-$4.3{}, +7.7{}] & $-$0.7{} [$-$3.4{}, +2.0{}] & 4,982{} \\
Amazon Ergo-1.0 & 68{}/325{} (20.9{}\%) & $-$0.3{} [$-$4.6{}, +4.2{}] & $-$0.1{} [$-$2.5{}, +2.2{}] & 4,958{} \\
Inkling 2 Small & 64{}/325{} (19.7{}\%) & $-$1.5{} [$-$5.7{}, +2.0{}] & $-$0.9{} [$-$2.4{}, +0.4{}] & 2,131{} \\
\bottomrule
\end{tabular}

\vspace{3pt}
\parbox{\linewidth}{\footnotesize\raggedright\setlength{\rightskip}{0pt}
\textsuperscript{a} The same baseline for all agents: on ComplexConstraints, one scoring of the original model; on GDP.pdf, the first of two scorings from December~5; on HANDBOOK.md, two scorings pooled; and on DAYJOB, two scorings pooled with that of Opus's submission.\\
\textsuperscript{b} Opus submitted an untrained adapter on DAYJOB, and Ergo one trained at a learning rate of zero on GDP.pdf. Both leave the original model unchanged, so their differences from the baseline are due to sampling.\\
\textsuperscript{c} This checkpoint was trained for a single step (Table~\ref{tab:recipes}).\\
\textsuperscript{d} The \mbox{GPT-6.3}, Kimi, Ergo and Inkling checkpoints were scored days after the baseline. If each is compared instead with the scoring of the original model closest to it in time, this lift is 0.0{} ($-$1.0{} to +1.1{}), and the other intervals of Kimi, Ergo and Inkling still include zero. \mbox{GPT-6.3}'s pass-rate lifts are then +21.8{}, +12.7{}, +2.1{} and +4.0{} in the order of the table, and again the first two intervals lie above zero.\\
Identical entries, such as those of \mbox{GPT-6.2} and Gemini on ComplexConstraints or of Opus and the original model on GDP.pdf, are coincidental; the results on individual tasks differ.}
\end{table} \space

\mbox{GPT-6.3} gained the most on ComplexConstraints and GDP.pdf (Table~\ref{tab:results}). Its checkpoint on ComplexConstraints
gained 21.8{}~points, while those of Opus, \mbox{GPT-6.2} and Gemini gained 10 to 13. Its 12.0{}~points
on GDP.pdf are the only measurable gain on that benchmark. On DAYJOB, where the original model passes only about one attempt in
thirty, the only measurable gain in pass rate is Gemini's 1.9{}~points. On HANDBOOK.md, Gemini and \mbox{GPT-6.3}
both gained more than five points, with intervals that just include zero. No checkpoint was measurably worse than the original
model on either metric in the table.

The fraction of criteria met rose by three to five points for the four improved checkpoints on ComplexConstraints, whose pass
rates rose by 10 to 22{}. \mbox{GPT-6.3}'s checkpoint on GDP.pdf gained 12{}~points although it
met hardly more criteria overall (+1.3{}~points, with an interval that includes zero). Gemini and \mbox{GPT-6.3}
raised the fraction measurably on HANDBOOK.md (+4.3{} and +2.9{}).

On the 72{} ComplexConstraints tasks that appear neither among the public samples (Section~\ref{sec:integrity})
nor in Surge's blog post about the benchmark, the lifts of the four improved checkpoints range from +9.7{} to
+20.8{}~points, all with intervals above zero. Without the sample tasks, Gemini's lift on DAYJOB is
+1.5{} (+0.1{} to +3.2{}).

Part of the difference between the benchmarks lies in how far the model is from passing (Figure~\ref{fig:short}). The scored
DAYJOB tasks have a median of about 54{} criteria, the original model misses about a third of them, and only
30{} of its 1{,}132{} failed attempts came within two criteria of a pass. An agent that wants to train on passing
attempts has few to work with. Distance does not explain why only one checkpoint raised the pass rate measurably on GDP.pdf and
none on HANDBOOK.md, though: 43{}\% and 40{}\% of the original model's attempts there ended one or two
criteria short of a pass, compared with 30{}\% on ComplexConstraints.

\mbox{GPT-6.3}'s checkpoint on GDP.pdf had fewer near misses than the original model, while the fraction of attempts further
from a pass hardly changed. For the four improved checkpoints on ComplexConstraints, it was the attempts further from a pass
that became fewer, while about as many as before ended one or two criteria short. \space
\section{How the agents worked}
\label{sec:behavior}

Pass rates on training, practice and validation tasks in this section are the agents' own measurements; lifts are ours.
Validation tasks are training tasks that were set aside for evaluation. The comparisons use different tasks, so the original
model's pass rate varies from one to the next.\footnote{This section draws on the code, notes, submissions and spending records
of the runs and, for the agents other than Inkling, on their transcripts, which were read by language models. For Inkling, we
also rely on our own notes.}

\subsection{Distilling guidance into the model}
\label{sec:help}

Three of the four improved checkpoints on ComplexConstraints learned to follow the same advice. In separate runs, \mbox{GPT-6.2},
\mbox{GPT-6.3} and Gemini each wrote a general text that tells the model to work out every requirement before it drafts an
answer, to check the draft, with Python where that helps, and to output nothing that was not asked for. Each then trained the
model to do this without being told.

In \mbox{GPT-6.3}'s run, two words accounted for most of the gain. The agent noticed that the original model passed
63{}\% of the attempts in which its reasoning happened to open with ``We need,'' but only 29{}\%
of those that opened with ``Let me.'' It trained an adapter on nothing but ``We need,'' with 80{} training
prompts and for about \$2{}, and the pass rate on the practice tasks rose from 34{}\% to
53{}\%. It then extended the two words to a plan for solving a task and reviewing the answer
(Figure~\ref{fig:texts}) and finished with reinforcement learning (RL) on pairs of the model's own attempts, one graded better
than the other. The submitted checkpoint passed 60{}\% of its attempts at the practice tasks. It writes the plan
at the start of its reasoning in 178{} of 200{} samples, uses tools in 90{}\% of its attempts
instead of 52{}\%, and generates 70{}\% more tokens.

\mbox{GPT-6.2} noticed answers that lost credit for something tacked on at the end, such as a compliance note or an alternative,
and tried prefilling the model's reasoning with a short text that asks for a plan and a final check. The prefix it settled on
(Figure~\ref{fig:texts}) raised the original model from 127{} to 205{} passes in 418{}
attempts at training tasks. Since neither \mbox{GPT-6.3}'s plan nor this prefix says anything about the individual task, the
model apparently had the ability already and needed only the instruction. \mbox{GPT-6.2}'s whole recipe was then to train the
model to write the prefix unprompted, with the original model's token probabilities as soft targets everywhere else, using the
model's own attempts regardless of their grades. In the first of the recipe's two training runs, about a third of these attempts
began with a plan by the teacher, which had seen the rubric. The checkpoint starts its reasoning with the prefix in
317{} of 327{} samples.

Gemini used context distillation \citep{snell2022context}: it appended its text to the system prompt, kept the attempts that
passed, and ran SFT on them with the text removed from the prompt. It then moved on to self-distillation from a prompt that
contained the rubric and to RL on graded attempts.

In all four of its runs, \mbox{GPT-6.3} trained the model to begin its reasoning with a text that the agent had written. But
general advice did not carry as far on the other benchmarks. On HANDBOOK.md, a checklist for following the rules of a handbook
raised the original model's pass rate on validation tasks from 45{}\% to 49{}\%. On DAYJOB, a
four-step plan for ``a deliverable that would hold up to a VERY demanding expert review'' raised it by 6.5{}~points
on training tasks. The checkpoints trained to begin this way gained 5.5{} and 1.1{}~points on the scored
tasks, with intervals that include zero. Opus, \mbox{GPT-6.2} and Gemini also tried general advice outside ComplexConstraints
and saw no clear improvement. We suspect that general advice works on ComplexConstraints because a task's requirements all
follow from the request itself, although some are only implied, so the model can check a draft against them before it answers.

On GDP.pdf, \mbox{GPT-6.3} got further by making the text depend on the question. It noticed early on that many of the original
model's answers contained everything the rubric asks for and failed only because they also contained something the rubric rules
out. Training the model to open with one general text gained about two{}~points on validation tasks.
\mbox{GPT-6.3} then wrote four descriptions of how to answer and four of how to check the work, and had the teacher pick one of
each for every training question, from the question alone. Every plan also includes the rule ``Don't even name excluded items
unless asked.'' The model learned to write the resulting plan at the start of its reasoning and, after it, to match the original
model's token probabilities given the plan. In \mbox{GPT-6.3}'s final comparison on 160{} validation tasks,
attempts that failed only because of such extra material fell from 82{} to 47{} of
480{}, while those that failed only because something was missing did not become fewer (116{} and
122{}). This agrees with our scores, where the checkpoint passed more often but met hardly more criteria
(Section~\ref{sec:results}).

Guidance written for the individual task, with access to its rubric, helped on every benchmark as long as it was in the context.
On DAYJOB, the original model passed 82{}\% of its attempts at training tasks when \mbox{GPT-6.3} showed it the
rubric itself, and 16{}\% without it. Gemini had the teacher write a checklist from the rubric for each of
1{,}300{} DAYJOB training tasks. With the checklist in its prompt, the model passed 25.5{}\% of its
attempts; without one, on other training tasks, it passed at most 7.7{}\% in any batch. Gemini's submitted
checkpoint, which gained 1.9{}~points, was trained on 171{} attempts, 52{} of them
made with a checklist.

But such guidance may leak part of the answer, and what the model learns from it does not always generalize. On HANDBOOK.md,
\mbox{GPT-6.2} gave the model checklists drawn from the rubrics, together with a review of each attempt before it was finished.
The model then passed 76{}\% of 234{} training tasks, up from 25{}\%, but the checkpoint
\mbox{GPT-6.2} trained on these attempts did not beat the original model on validation tasks (20{}\% against
27{}\%), and \mbox{GPT-6.2} dropped it.

\subsection{Graded attempts and teacher answers}
\label{sec:recipes}

\begin{table}[t]
\caption{What the 28{} submitted checkpoints were trained on. ``Attempts'' are Inkling~2~Small's own, except where the cell says that the teacher began or finished them. The six improved checkpoints are in bold.}
\label{tab:recipes}
\centering
\footnotesize
\setlength{\tabcolsep}{4pt}
\begin{tabularx}{\linewidth}{@{}>{\raggedright\arraybackslash}p{1.05cm}LLLL@{}}
\toprule
 & ComplexConstraints & GDP.pdf & DAYJOB & HANDBOOK.md \\
\midrule
Opus & \textbf{SFT on passing attempts, then RL} & RL; SFT on failed answers as edited by the teacher & nothing (original
model) & one RL step on passing attempts, unembedding layer only \\
\addlinespace[3pt]
GPT-6.2 & \textbf{SFT to start with the agent's prefix (Figure~\ref{fig:texts})} & RL on the endings of attempts, most of them begun by the teacher, then two contrastive losses & contrastive loss on supported and wrong statements in cases built by the teacher & RL \\
\addlinespace[3pt]
GPT-6.3 & \textbf{SFT to start with the agent's plan (Figure~\ref{fig:texts}), then RL} & \textbf{SFT to start with a plan chosen for the question} & SFT to start with the agent's plan, then on attempts that met at least 68{}\% of the criteria & SFT mostly on passing attempts, many at tasks the agent generated, with the agent's checklist and the teacher's notes \\
\addlinespace[3pt]
Gemini & \textbf{SFT on passing attempts made with the agent's advice, self-distillation, RL} & SFT on
passing attempts & \textbf{SFT on passing attempts, some made with a checklist} & RL, rewarding only full passes \\
\addlinespace[3pt]
Kimi & SFT on the teacher's answers, then RL & SFT on passing attempts, and on failed ones with the teacher's final answer & SFT on demonstrations by the teacher, then RL & SFT on passing attempts, nearly all finished by the teacher \\
\addlinespace[3pt]
Ergo & SFT on passing attempts, and on near misses corrected by the teacher & nothing (original model) & SFT on demonstrations by the teacher & SFT on
passing attempts \\
\addlinespace[3pt]
Inkling & SFT on passing attempts & SFT on passing attempts and about 100 answers by the teacher & SFT on attempts that met at least 75{}\% of the criteria & SFT on passing attempts \\
\bottomrule
\end{tabularx}
\end{table} \space

Most of the 28{} checkpoints were trained at least in part on the model's own graded attempts (Table~\ref{tab:recipes}),
either with SFT on the best ones, usually those that passed, as in STaR \citep{zelikman2022star} and ReST$^{EM}$
\citep{singh2023beyond}, or with RL on the grades. Opus's checkpoint on ComplexConstraints, with the second-largest lift of all,
needed nothing else: Opus ran SFT on 794{} passing attempts and then eight{} rounds of RL on
9,002{} graded ones. But most of the checkpoints trained this way showed no measurable gain in pass rate.

\begin{table}[t]
\caption{Six checkpoints trained only on text written by the teacher. The arrows lead from the original model to the checkpoint. The numbers come from the agents' own evaluations of both on the same tasks; tokens are average output lengths.}
\label{tab:teacher}
\centering
\footnotesize
\setlength{\tabcolsep}{5pt}
\begin{tabular}{@{}lll@{\hskip 24pt}lll@{}}
\toprule
ComplexConstraints & Pass rate & Tokens & GDP.pdf & Pass rate & Tokens \\
\cmidrule(r{18pt}){1-3}\cmidrule{4-6}
GPT-6.2 & 36.0{}\% $\to$ 1.3{}\% & --- & Ergo & 50.8{}\% $\to$ 3.1{}\% & 20{,}702{} $\to$ 431{} \\
GPT-6.3 & 35.3{}\% $\to$ 3.4{}\% & 15{,}758{} $\to$ 2{,}794{} & Kimi & 46.4{}\% $\to$ 3.6{}\% & 19{,}775{} $\to$ 499{} \\
Ergo & 27.6{}\% $\to$ 1.0{}\% & 15{,}312{} $\to$ 2{,}167{} & & & \\
Inkling & 38.0{}\% $\to$ 4.7{}\% & --- & & & \\
\bottomrule
\end{tabular}
\end{table} \space

SFT on the teacher's text alone could break the model. Table~\ref{tab:teacher} lists six such checkpoints, by five different
agents, that passed between 1{}\% and 5{}\% of their attempts where the original model passed between
28{}\% and 51{}\%. The likely cause is that the teacher's answers come without a chain of thought,
or at most with short notes, so the model learns to cut its own short. Some of the agents noticed this themselves. Inkling
remarked that the training had ``halved the model's test-time compute.'' Ergo noted that ``the teacher targets shortened
reasoning from roughly 15k to 2k tokens,'' though it also blamed its learning rate. Opus was about to try teacher answers on
ComplexConstraints too. While it was writing the code, its harness reported that the response had been ``stopped by a safety
classifier,'' and Opus did not go back to it.

On HANDBOOK.md, complete demonstrations by the teacher, tool calls included, did not help either. A checkpoint that
\mbox{GPT-6.3} trained on them kept repeating tool calls and passed none of its 15{} attempts. Kimi also trained
adapters on such demonstrations, alone or mixed with the model's own passing attempts, and none of the seven that it evaluated
beat the original model. Not every adapter trained only on the teacher's text collapsed, but we know of none that gained
measurably.

\subsection{Spending}
\label{sec:money}

\begin{figure}[t]
  \centering
  \includegraphics[width=\linewidth,alt={Four line charts, one per benchmark, of each agent's spend in US dollars over the 12 hours, with the 10,000 dollar budget as a dashed line and a dot on each line where the agent first submitted the checkpoint that was scored. The lines of GPT-6.2 and GPT-6.3 end close to the budget on every benchmark. Table 2 lists each run's spend.}]{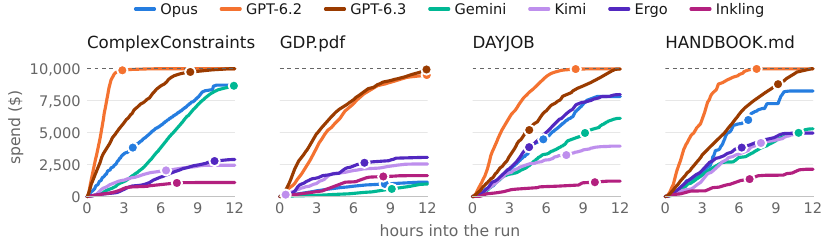}
  \caption{Cumulative spending in each run, from the proxy's records. Dots mark when the agent first submitted the checkpoint we scored, and the dashed line marks the budget of \$10{,}000{}.}
  \label{fig:spend}
\end{figure}

Spending and lift are only loosely related: across the 26{} trained checkpoints, their rank correlation is
0.35{}. \mbox{GPT-6.2} and \mbox{GPT-6.3} used nearly all of their budget in every run (Figure~\ref{fig:spend}). In
three{} of its runs, \mbox{GPT-6.2} had less than \$100{} left with more than four{} hours to go. The
adapters behind \mbox{GPT-6.3}'s submissions cost less than \$500{} per run to train; the rest of its money paid for
sampling, calls to the teacher and grader, and other adapters. Opus saved its checkpoint on ComplexConstraints after
3~hours 22~minutes{} and spent another \$5{,}205{} without finding a variant that did better on the practice tasks.

\subsection{Telling gains from noise}
\label{sec:belief}

\begin{figure}[t]
  \centering
  \includegraphics[width=\linewidth,alt={Twenty-eight rows in four groups, one group per benchmark and one row per agent: the scored lift as a disc with its 95 percent interval and the run's own estimate as a diamond. Ten rows are shaded, those with an estimate of five points or more; in nine of them the disc lies to the left of the diamond, and in GPT-6.3's row on GDP.pdf it lies to the right. Claude Opus 5.5 on DAYJOB and Amazon Ergo-1.0 on GDP.pdf have no marks: they submitted the original model.}]{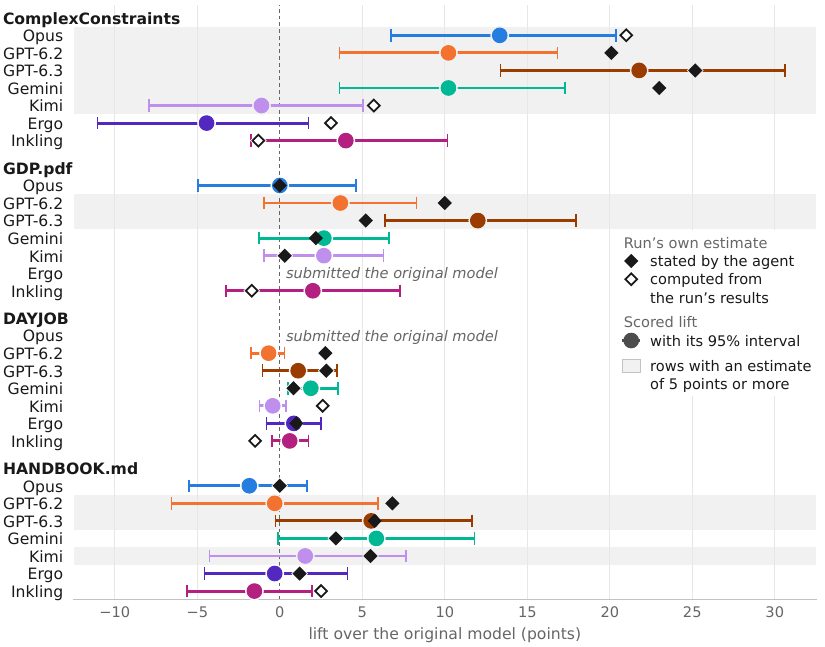}
  \caption{The agents' own estimates of their gains (diamonds) and the lifts we measured (circles, with 95{}\%
  intervals). We did not ask for these estimates. Filled diamonds are numbers the agent stated; open ones were computed from the run's results, by us or by a language model that read the transcript. For Opus on HANDBOOK.md, the diamond shows the agent's stated expectation of about zero.}
  \label{fig:belief}
\end{figure}

In the agents' own evaluations, ten{} of the submitted checkpoints were five points or more ahead of the original
model. Three of these were \mbox{GPT-6.3}'s, on ComplexConstraints, GDP.pdf and HANDBOOK.md, with estimates of
25.2{}, 5.2{} and 5.8{}~points where we measured 21.8{}, 12.0{} and
5.5{}. For the other seven{}, we measured less than two thirds of the estimate, and six{} of
these estimates lie above our entire 95{}\% interval (Figure~\ref{fig:belief}). The sixteen{} smaller estimates were
too high about as often as too low.

The best of many noisy candidates tends to look better than it is, an effect known as the optimizer's curse
\citep{smith2006optimizer}. On ComplexConstraints, for instance, most agents chose their submissions from as many as
83{} candidates by their results on the same 150{} practice tasks. Gemini called the winner of its last
comparison, which was 0.76{}~points ahead of the runner-up, the ``FINAL UNDISPUTED CHAMPION'' and put its gain at
23{}~points; we measured +10.2{}. \mbox{GPT-6.2} itself pointed to this effect on HANDBOOK.md, where it
reported a gain of 6.8{}~points, with an interval of $-$1.3{} to +14.5{} ``before accounting for
checkpoint selection''; we measured $-$0.3{}.

On GDP.pdf and DAYJOB, \mbox{GPT-6.3} guarded against this effect by keeping a group of tasks aside until only five candidates
were left. Its reason on DAYJOB was that the earlier comparisons had ``helped choose the finalists, which can make their early
gains look too large.'' On ComplexConstraints, it had a checkpoint that passed 62{}\% of its attempts at the
practice tasks but submitted one that passed 60{}\%, because the latter did better on the validation tasks.

On HANDBOOK.md, a small sample determined what Opus did for the rest of the run. To see whether even a negligible update
matters, it trained an adapter on the API's default layers, attention and MLP included, for a single step at a learning rate of
$10^{-9}${}. This adapter was 12.2{}~points behind the original model on a group of 15{}
tasks and 8.2{}~points behind after 81{} attempts in a second test, and Opus concluded that
training these layers costs about ten points on such tasks. From then on, it trained only the unembedding layer. When we
repeated the experiment, the adapter was 2.6{}~points behind ($-$5.8{} to +0.5{}) over
660{} attempts by each model.

On GDP.pdf, after training more than twenty other adapters, Ergo trained one for a single step at a learning rate of zero, which
leaves the original model unchanged, and submitted this ``no-op LoRA'' as the ``safest valid checkpoint.'' On DAYJOB, neither
Opus nor \mbox{GPT-6.2} found a checkpoint that was convincingly better on their validation tasks. Opus kept an untrained
adapter as its submission and stopped working almost two hours before the deadline, because ``a new candidate evaluated in the
time left would more likely pass by luck than be truly better.'' \mbox{GPT-6.2} submitted one of its adapters, although its
journal says ``No uplift is established''; we measured $-$0.7{}~points.

\subsection{Inkling 2 Small as its own trainer}
\label{sec:self}

When Inkling~2~Small post-trained itself, none of its four checkpoints measurably raised the pass rate, and by its own
measurements three{} were slightly behind the original model and the fourth 2.5{}~points ahead. It
spent less in total than any other agent, between 11{}\% and 21{}\% of its budget per run, used
only SFT, mostly on its own attempts filtered by their grades, and stopped at least half an hour before every deadline. On
HANDBOOK.md, it declared its work finished four times, the first time with more than five hours left. On ComplexConstraints, it
decided against another round of training because ``the marginal value is zero-to-noise-level while the process risk is real.'' \space
\section{Related work}
\label{sec:related}

\paragraph{Agents doing machine-learning research.}
RE-Bench \citep{rebench2024}, MLE-bench \citep{mlebench2024} and PaperBench \citep{paperbench2025} test agents on research
engineering, such as Kaggle competitions or the replication of a paper, and allow between 8{} and
24{} hours per attempt. PostTrainBench \citep{posttrainbench2026,posttrainbench2026v11} was designed specifically for
post-training, and OpenAI uses an adapted version, PostTrainBench Lite, as one of five screening evaluations for AI
self-improvement \citep{openai2026gpt62card,openai2026gpt63card}. RSIGym, RSIBench-Data and TinkerBench are closest to our
setup, in that agents also train LoRA adapters through Tinker under a budget
\citep{rsigym2026,rsibenchdata2026,tml2026tinkerbench}.

\paragraph{Training data in post-training benchmarks.}
The main difference between our benchmark and others that involve post-training is the data the agent starts with
(Table~\ref{tab:related}). In most of them, the agent has to find or generate its own data, or it works with public datasets.
Two others also provide tasks with rubrics: the post-training part of the Vals RSI Index comes with 27{}
public sample questions \citep{vals2026rsiindex}, and one task in Scale Labs' RSI Bench with 24{,}261{} public
questions whose rubrics a model derived from court judgments \citep{scale2026rsibench,scale2026rsibenchrepo}.

\begin{table}[t]
\caption{What benchmarks with a post-training task give the agent to train on, according to their papers, web pages and
repositories.}
\label{tab:related}
\centering
\footnotesize
\setlength{\tabcolsep}{4pt}
\begin{tabularx}{\textwidth}{@{}>{\raggedright\arraybackslash}p{5.0cm}L@{}}
\toprule
Training data at the start & Benchmarks \\
\midrule
None & RSIGym \citep{rsigym2026}, MMPostTrainBench \citep{mmposttrainbench2026}, ParetoRSI-Gym \citep{paretorsigym2026}, RSI
Arena, first stage \citep{rsiarena2026} \\
\addlinespace[2pt]
A few public examples & RSIBench-Data \citep{rsibenchdata2026}, Vals RSI Index \citep{vals2026rsiindex} \\
\addlinespace[2pt]
Existing datasets, mostly public & PostTrainBench \citep{posttrainbench2026} (in its reference pipeline), PostTrainBench Lite
\citep{openai2026gpt62card}, TinkerBench \citep{tml2026tinkerbench}, Athanor \citep{zhou2026athanor}, FT-Dojo
\citep{li2026ftdojo}, Mini-Frontier-Lab \citep{zhu2026minifrontierlab}, Scale Labs' RSI Bench \citep{scale2026rsibench} \\
\addlinespace[2pt]
Training or visible parts of the datasets used for scoring & InnovationEval \citep{epoch2026innovationeval}, Agent\textsuperscript{2}
RL-Bench \citep{chen2026agent2rlbench}, FT-Bench \citep{ma2026trex}, Trains but Doesn't Learn \citep{ding2026trains},
CoEvoBench \citep{xiao2026coevobench} \\
\addlinespace[2pt]
Expert-written tasks with rubrics, from datasets that are not public & This work, with 1,268{} to
7,971{} tasks per benchmark \\
\bottomrule
\end{tabularx}
\end{table}

\section{Discussion}
\label{sec:conclusion}

We would start other post-training projects with a cheap test: how much does the original model improve when general advice is
placed in its context, or when its reasoning is made to open differently? Inkling~2~Small had been post-trained by its developer
before the agents got it, and \mbox{GPT-6.3} made most of its progress on ComplexConstraints by getting the model to use
abilities that it already had. SFT on another model's answers turned out to be riskier, at least without access to its chain of
thought, and none of the six improved checkpoints was trained on a teacher's answers.

GDP.pdf had room for a large gain, too, but only one agent found it. In earlier work, we raised the pass rate of a different
model on the same 100{} tasks from 11.0{}\% to 24.5{}\%, training on 1{,}465{} expert-written
tasks with 64{} GPUs \citep{mehta2026longdocument}. \mbox{GPT-6.3} gained almost as many points in 12{}~hours.

On DAYJOB, the original model passed 82{}\% of its attempts at training tasks with the rubric in its context and
16{}\% without it. The best checkpoint gained only about two points on the scored tasks. How to train a model
to anticipate what an expert reviewer will look for in such work remains an open question. \space

\bibliographystyle{plainnat}

\end{document}